\documentclass[12pt]{article}

\usepackage{amsmath,amssymb,amsthm}
\usepackage{optidef}
\usepackage[backend=biber, style=authoryear-icomp, maxbibnames=99, ibidtracker=false]{biblatex}
\usepackage{hyperref}
\hypersetup{
    colorlinks=false,
    pdfborder={0 0 0.5},
    citebordercolor={0 1 0},
    linkbordercolor={1 0 0},
    urlbordercolor={0 0 1}
}
\usepackage{fancyhdr}
\usepackage{bm}

\usepackage{graphicx, caption}
\usepackage[a4paper, width=150mm, top=25mm, bottom=25mm]{geometry}
\usepackage{algorithm}
\usepackage{algpseudocode}
\usepackage{booktabs}
\usepackage{array}
\usepackage{float}
\usepackage{setspace}
\usepackage{xcolor}

\newtheorem{proposition}{Proposition}

\title{\textbf{Robust Interpretable Learning via a Single Optimal Classification Tree Trained Across Bagged Samples}}

\author{%
    \begin{tabular}[t]{c@{\hspace{3em}}c}
        \textbf{Nolan Alexander} & \textbf{Henning Mortveit} \\
        Systems and Information & Systems and Information \\
        Engineering & Engineering \\
        University of Virginia & University of Virginia \\
        \texttt{nka5we@virginia.edu} & \texttt{hsm2v@virginia.edu}
    \end{tabular}
}

\date{June 2026}

\begin{document}

\maketitle
\thispagestyle{empty}

\begin{abstract}
\noindent Decision trees are among the most interpretable classifiers, offering transparent reasoning that practitioners can explain. Classical methods such as CART construct trees by greedily selecting splits one node at a time without considering how each split affects further splits down the tree. Optimal Classification Trees (OCT) address this by formulating tree construction as a mixed-integer optimization (MIO) problem that jointly optimizes all splits simultaneously. Despite achieving global optimality over the training sample, OCT is trained on a single realization of the data and minimizes loss on that sample alone, which may not reflect the loss on out-of-sample data. This paper introduces the Optimal Classification Tree with Bagging (OCT-B), a MIO formulation that incorporates bootstrap aggregation directly into the training objective of a single, interpretable decision tree. Rather than minimizing misclassification on one training sample, OCT-B's training objective averages a single tree's normalized misclassification loss over $B$ bootstrap samples, yielding a Monte Carlo approximation to the bootstrap expected deployed loss. This paper shows that the OCT is a feasible point of OCT-B, so the OCT-B optimum achieves an OCT-B objective value no worse than that of the OCT optimum. This paper further argues that the OCT-B objective is a closer approximation to the population expected loss than the OCT objective, and shows that the loss term of the OCT-B objective converges to the bootstrap expected deployed loss as~$B \to \infty$. To keep OCT-B tractable as $B$ grows, this paper provides a Benders decomposition that removes the per-bag routing variables from the master problem and evaluates the per-bag losses analytically in a subproblem. Empirical results are forthcoming.
\end{abstract}


\newpage

\section{Introduction}
\label{sec:introduction}

Classification is an important class of supervised learning problems that arises across many application domains where the goal is to predict the class label of an observation from its features.
Applications include clinical diagnosis, fraud detection, and loan approval.
In many such settings, practitioners require not only accurate predictions but also predictions whose reasoning is transparent and auditable.
This motivates the study of interpretable classifiers, including linear models and decision trees, whose decision-making process a non-technical practitioner can follow.

Among interpretable classifiers, decision trees occupy a central role.
The Classification and Regression Tree (CART) algorithm of \textcite{breimanClassificationRegressionTrees1984} constructs a single tree by greedily and recursively selecting feature splits to maximize class separation.
A user can trace any prediction through the branches of the tree to understand why a particular class was assigned.
A well-known limitation of CART, however, is its greedy construction: each split is chosen locally to maximize an impurity measure at that node, without accounting for the effect on further splits down the tree, which can produce globally suboptimal trees.

\textcite{bertsimasOptimalClassificationTrees2017} addressed this limitation by formulating the problem of learning a globally optimal decision tree as a mixed-integer optimization (MIO) problem, yielding the Optimal Classification Tree (OCT).
By jointly optimizing all splits of the tree simultaneously, OCT has been shown to outperform CART in out-of-sample accuracy on average across benchmark datasets.
However, \textcite{bertsimasOptimalClassificationTrees2017} also find that OCT is generally dominated by the random forest \parencite{breimanRandomForests2001}. The random forest achieves lower prediction variance by aggregating many trees trained on bootstrap samples, at the cost of interpretability.
This gap reflects a general limitation of single-tree methods: minimizing training loss on one realization of the data can yield trees that do not generalize well to new observations.

We propose OCT-B, which addresses this limitation by incorporating bootstrap aggregation directly into the OCT training objective.
OCT-B constructs a single, interpretable decision tree by minimizing the average normalized misclassification loss across $B$ bootstrap samples.
This objective averages over the bootstrap distribution, a nonparametric estimate of the data-generating distribution, and is therefore expected to be a closer approximation to the true out-of-sample loss than the standard OCT objective.
The intent is for OCT-B to retain the global optimality and interpretability of OCT while gaining some robustness to overfitting through the bagging-based objective.

Prior work on approximating random forests with a single decision tree includes \textcite{domingosKnowledgeDiscoveryMultiple1998}, \textcite{ferriEnsembleMethodsComprehensible2002}, and \textcite{zhouInterpretingModelsSingle2016}, all of whom generate artificial data under assumptions about the data-generating process.
\textcite{perezConsolidatedTreesAnalysis2006} use resampling but retain a greedy split-selection procedure.
\textcite{vanasscheSeeingForestTrees2007} restrict the split search space to splits appearing in an existing ensemble.
Each of these approaches carries meaningful limitations, including reliance on data-generating assumptions, greedy construction, or a constrained search space.
OCT-B does not require artificial data generation, does not use greedy splits, and does not restrict the search space.

The OCT literature has grown substantially since \textcite{bertsimasOptimalClassificationTrees2017}.
Alternative MIO and dynamic-programming formulations have been developed to reduce computation time \parencite{verwerLearningOptimalClassification2019, aglinLearningOptimalDecision2020, aghaeiStrongOptimalClassification2023, britaOptimalClassificationTrees2025}.
Extensions address imbalanced data and generalized objectives such as F-score and AUC \parencite{linGeneralizedScalableOptimal2020, demirovicOptimalDecisionTrees2021}, sparsity \parencite{huOptimalSparseDecision2019}, fairness \parencite{joLearningOptimalFair2023}, prescriptive settings \parencite{joLearningOptimalPrescriptive2023}, and robustness to distribution shift \parencite{justinLearningOptimalClassification2025}.
\textcite{blanqueroOptimalRandomizedClassification2021} propose a continuous-optimization approach yielding a stochastic tree with probabilistic routing at each node.

Recent work has also studied models that assign input-dependent weights to tree ensembles.
Adaptive Forests \parencite{bertsimasAdaptiveForestsClassification2025} apply instance-specific weights to large ensembles of CART trees via the Optimal Predictive-Policy Tree framework.
The Mixture of Decision Trees (MoDT) model \parencite{bruggenjurgenMixtureDecisionTrees2022} uses a linear gating function to route each input to a specific tree expert in an ensemble.
\textcite{blancoMathematicalProgrammingApproach2024} propose Weighted Optimal Classification Forests (WOCF), a MIO formulation that jointly constructs multiple classification trees with weighted majority voting.
All three approaches produce ensembles of multiple trees, which sacrifices the interpretability of a single decision tree.
OCT-B is distinct in that it constructs a single, globally optimized tree trained by a bagging-based objective, preserving full interpretability while incorporating bootstrap aggregation into the training objective rather than the model structure.

The remainder of this paper is organized as follows.
Section~\ref{sec:background} establishes notation and reviews the OCT formulation.
Section~\ref{sec:methodology} introduces the OCT-B formulation, including the modified objective function and structural constraints based on routing the original training sample.
Section~\ref{sec:computational} describes computational techniques for scalability, including a Benders decomposition approach that avoids instantiating routing variables for each bag.
Section~\ref{sec:theory} provides theoretical motivation for the approach.
Section~\ref{sec:empirical} describes the planned empirical evaluation.
Section~\ref{sec:conclusion} concludes with directions for future work.

\section{Background}
\label{sec:background}

\subsection{Notation}
\label{subsec:notation}
We are given training data $\mathcal{D} = \{(\bm{x}_i, y_i),\, i = 1,\ldots,n\}$ with design matrix $\bm{X} \in \mathbb{R}^{n \times p}$ scaled to $[0,1]$ and class labels $y_i \in \{1,\ldots,K\}$.
Let $Y_{ik} = +1$ if $y_i = k$ and $-1$ otherwise denote the signed label encoding, and let $\hat{L} = n - \max_{k} \sum_{i=1}^n \mathbf{1}(y_i = k)$ be the baseline misclassification count from predicting the majority class.

For a tree of maximum depth $D$, let $\mathcal{T}_\text{B}$ and $\mathcal{T}_\text{L}$ denote the sets of branch- (internal) and leaf (terminal) nodes, with $|\mathcal{T}_\text{B}| = 2^D - 1$ and $|\mathcal{T}_\text{L}| = 2^D$.
For any leaf $t$, $A_\text{L}(t)$ and $A_\text{R}(t)$ denote its ancestors reached by the left and right branch, and $P(t)$ denotes the parent of node $t$.

The tree structure is encoded at each branch node $t \in \mathcal{T}_\text{B}$ by the binary variables $d_t \in \{0,1\}$ (whether node $t$ performs a split) and $a_{jt} \in \{0,1\}$ (whether feature $j$ is used at the split, $j = 1,\ldots,p$), together with the continuous threshold $\tau_t \in [0,1]$.
The routing variables $z_{it} \in \{0,1\}$ and $\ell_t \in \{0,1\}$ indicate whether observation $i$ is assigned to leaf $t \in \mathcal{T}_\text{L}$ and whether leaf $t$ is reached by at least one original observation, respectively.
The leaf-class indicator $c_{kt} \in \{0,1\}$ equals one if leaf $t$ is assigned class $k$, for $k = 1, \ldots, K$.
The continuous accounting variables at each leaf $t$ are the class-$k$ count $N_{kt} \ge 0$, the total count $N_t \ge 0$, and the misclassification count $L_t \ge 0$.

The complexity penalty $\alpha \ge 0$ controls tree size by penalizing active branch nodes, $N_\text{min}$ is the minimum original samples per active leaf, and $\hat{L}$ (defined above) normalizes the loss.
The tie-breaker slack $\delta = \min_j \delta_j$, with $\delta_j$ half the smallest non-zero difference between adjacent values of feature $j$, acts as a strict-inequality surrogate in the routing constraints (Section~\ref{subsec:oct}).
The big-$M$ constants $M_{\mathrm{L}} = 1$ and $M_{\mathrm{R}} = 1 + \delta$ make each routing constraint trivially satisfied when $z_{it} = 0$.
At an active node the left-branch constraint reduces to $\bm{a}^\top \bm{x}_i \leq \tau_m + 1$, which is trivial since $\bm{a}^\top \bm{x}_i, \tau_m \leq 1$.
The value $M_{\mathrm{R}} = 1 + \delta$ accommodates the $+d_m \delta$ term on the right-branch constraint.

The OCT-B-specific bag-indexed variables and parameters are introduced in Section~\ref{subsec:octb_objective}.
Tables~\ref{tab:binary_decision_variables}--\ref{tab:parameters_constants} summarize the variables and parameters.
The Type column in Tables~\ref{tab:binary_decision_variables} and~\ref{tab:continuous_decision_variables} distinguishes \emph{tree variables} (which control the tree shape) from \emph{data variables} (which can be computed from the data given a fixed tree).

\begin{table}[H]
\centering
\caption{Binary decision variables in the OCT/OCT-B formulation.}
\label{tab:binary_decision_variables}
\begin{tabular}{lp{7.5cm}ll}
\toprule
\textbf{Variable} & \textbf{Definition} & \textbf{Domain} & \textbf{Type} \\ \midrule
$a_{jt}$ & 1 if feature $j$ splits at branch node $t$; 0 otherwise & $j\!=\!1,\ldots,p;\; t \in \mathcal{T}_\text{B}$ & Tree \\
$d_t$ & 1 if node $t$ performs a split; 0 otherwise & $t \in \mathcal{T}_\text{B}$ & Tree \\
$z_{it}$ & 1 if original observation $i$ is assigned to leaf $t$; 0 otherwise. In OCT-B, $z_{it}^{(b)}$ is the analogous indicator for bootstrap sample $i$ of bag $b$. & $i\!=\!1,\ldots,n;\; t \in \mathcal{T}_\text{L}$ & Tree \\
$\ell_t$ & 1 if leaf $t$ is reached by at least one original observation; 0 otherwise & $t \in \mathcal{T}_\text{L}$ & Tree \\
$c_{kt}$ & 1 if leaf $t$ is assigned class $k$; 0 otherwise. In OCT-B, $c_{kt}$ is shared across bags and is determined by the original-data majority class at leaf $t$ (Section~\ref{subsec:octb_shared_c}). & $k\!=\!1,\ldots,K;\; t \in \mathcal{T}_\text{L}$ & Data \\ \bottomrule
\end{tabular}
\end{table}

\begin{table}[H]
\centering
\caption{Continuous decision variables in the OCT/OCT-B formulation.}
\label{tab:continuous_decision_variables}
\begin{tabular}{lp{7.5cm}ll}
\toprule
\textbf{Variable} & \textbf{Definition} & \textbf{Domain} & \textbf{Type} \\ \midrule
$\tau_t \in [0,1]$ & Threshold for the split at branch node $t$ & $t \in \mathcal{T}_\text{B}$ & Tree \\
$L_t \ge 0$ & Misclassification count at leaf $t$ (OCT); $L_t^{(b)}$ for bag $b$ in OCT-B & $t \in \mathcal{T}_\text{L}$ & Data \\
$N_{kt} \ge 0$ & Number of class-$k$ original-data points at leaf $t$; $N_{kt}^{(b)}$ for bag $b$ in OCT-B & $k\!=\!1,\ldots,K;\; t \in \mathcal{T}_\text{L}$ & Data \\
$N_t \ge 0$ & Total number of points at leaf $t$ (OCT); $N_t^{(b)}$ for bag $b$ in OCT-B & $t \in \mathcal{T}_\text{L}$ & Data \\ \bottomrule
\end{tabular}
\end{table}

\begin{table}[H]
\centering
\caption{Parameters and constants in the OCT/OCT-B formulation.}
\label{tab:parameters_constants}
\begin{tabular}{lp{8.5cm}l}
\toprule
\textbf{Parameter} & \textbf{Definition} & \textbf{Domain} \\ \midrule
$\alpha \geq 0$ & Complexity penalty that controls tree size & Scalar \\
$N_\text{min}$ & Minimum original samples per active leaf & Scalar \\
$\hat{L}$ & Baseline misclassification (majority-class predictor) on the original training set. In OCT-B, $\hat{L}^{(b)}$ is the count on bootstrap sample $b$. & Scalar \\
$Y_{ik}$ & $+1$ if~$y_i = k$, $-1$ otherwise. In bag-indexed constraints, $Y_{ik}^{(b)}$ uses the bag labels $y_i^{(b)}$. & $i\!=\!1,\ldots,n;\; k\!=\!1,\ldots,K$ \\
$M_{\mathrm{L}} = 1$ & Big-$M$ for left-branch constraints. & Scalar \\
$M_{\mathrm{R}} = 1 + \delta$ & Big-$M$ for right-branch constraints. & Scalar \\
$\delta_j$ & Minimum non-zero gap between feature-$j$ value and any candidate threshold (half the smallest data-value gap) & $j\!=\!1,\ldots,p$ \\
$\delta$ & Smallest of~$\delta_j$ across features. & Scalar \\ \bottomrule
\end{tabular}
\end{table}

\subsection{Optimal Classification Trees}
\label{subsec:oct}

\paragraph{Routing convention.}
We adopt the standard CART convention $\bm{a}^\top \bm{x}_i \leq \tau \Rightarrow \text{left}$, $\bm{a}^\top \bm{x}_i > \tau \Rightarrow \text{right}$, with $\tau_t$ continuous on $[0,1]$.
Because the MIP solver supports only $\geq$ and $\leq$, the strict CART rule $\bm{a}^\top \bm{x}_i > \tau$ at active branch nodes is written as $\bm{a}^\top \bm{x}_i \geq \tau + \delta$ (with $\delta$ from Section~\ref{subsec:notation}).
A point at $\bm{a}^\top \bm{x}_i = \tau$ then fails the right constraint and is routed left as CART requires.
The relaxation is without loss of optimality because an optimal tree can always be realized with $\tau$ at a midpoint between adjacent unique feature values, where no training point falls in $(\tau, \tau + \delta)$.
Because $\tau_t$ is continuous, a CART warm start can be used to initialize the OCT MIP, supplying CART's split thresholds directly as $\tau_t$ values without rounding.

Our formulation differs from \textcite{bertsimasOptimalClassificationTrees2017} in two ways.
First, Bertsimas et al.\ apply a per-feature slack $\bm{\varepsilon}_j$ (the smallest gap between adjacent values of feature $j$) to the left-routing constraint, $\bm{a}^\top \bm{x}_i + \bm{\varepsilon}_j \leq \tau$. This shifts the training-time left cutoff to $\tau - \varepsilon_j$.
A test point in $(\tau - \varepsilon_j, \tau]$ then routes left at deployment even though the optimizer treated that region as right-side during training.
We instead apply a single scalar slack $\delta$ to the right-routing constraint, leaving the left-routing rule identical at training and deployment.
Second, at inactive branch nodes ($d_t = 0$) with $\bm{a}_t = \bm{0}, \tau_t = 0$, Bertsimas's left routing constraint $\bm{a}_t^\top(\bm{x}_i + \bm{\varepsilon}) \leq \tau_t + M_1(1 - z_{it})$ reduces to $0 \leq M_1(1 - z_{it})$. This is satisfied for any $z_{it}$ and so fails to enforce the intended go-right routing.
We correct this by adding a $+M_{\mathrm{L}}(1 - d_t)$ term to the left-branch constraint. The added term forces $z_{it} = 0$ at all left descendants whenever $d_t = 0$.

The complete OCT formulation, which OCT-B modifies in Section~\ref{sec:methodology}, is

\begin{equation} \label{eq:oct}
\begin{aligned}
\min \quad & \frac{1}{\hat{L}} \sum_{t \in \mathcal{T}_\text{L}} L_t + \alpha \sum_{t \in \mathcal{T}_\text{B}} d_t \\[4pt]
\text{s.t.} \quad
& L_t \geq N_t - N_{kt} - n(1 - c_{kt}), && k = 1,\ldots,K,\; \forall t \in \mathcal{T}_\text{L}, \\
& L_t \leq N_t - N_{kt} + n\, c_{kt}, && k = 1,\ldots,K,\; \forall t \in \mathcal{T}_\text{L}, \\
& L_t \geq 0, && \forall t \in \mathcal{T}_\text{L}, \\
& N_{kt} = \tfrac{1}{2} \sum_{i=1}^n (1 + Y_{ik})\, z_{it}, && k = 1,\ldots,K,\; \forall t \in \mathcal{T}_\text{L}, \\
& N_t = \sum_{i=1}^n z_{it}, && \forall t \in \mathcal{T}_\text{L}, \\
& \sum_{k=1}^K c_{kt} = \ell_t, && \forall t \in \mathcal{T}_\text{L}, \\
& \bm{a}_m^\top \bm{x}_i \geq \tau_m + d_m \delta - M_{\mathrm{R}}(1 - z_{it}), && i=1,\ldots,n,\; \forall t \in \mathcal{T}_\text{L},\; \forall m \in A_\text{R}(t), \\
& \bm{a}_m^\top \bm{x}_i + M_{\mathrm{L}}(1 - d_m) \leq \tau_m + M_{\mathrm{L}}(1 - z_{it}), && i=1,\ldots,n,\; \forall t \in \mathcal{T}_\text{L},\; \forall m \in A_\text{L}(t), \\
& \sum_{t \in \mathcal{T}_\text{L}} z_{it} = 1, && i = 1,\ldots,n, \\
& z_{it} \leq \ell_t, && \forall t \in \mathcal{T}_\text{L}, \\
& \sum_{i=1}^n z_{it} \geq N_\text{min}\, \ell_t, && \forall t \in \mathcal{T}_\text{L}, \\
& \sum_{j=1}^p a_{jt} = d_t, && \forall t \in \mathcal{T}_\text{B}, \\
& 0 \leq \tau_t \leq d_t, && \forall t \in \mathcal{T}_\text{B}, \\
& d_t \leq d_{P(t)}, && \forall t \in \mathcal{T}_\text{B} \setminus \{1\}, \\
& z_{it},\, \ell_t,\, c_{kt} \in \{0,1\}, && i=1,\ldots,n,\; k=1,\ldots,K,\; \forall t \in \mathcal{T}_\text{L}, \\
& a_{jt},\, d_t \in \{0,1\}, && j=1,\ldots,p,\; \forall t \in \mathcal{T}_\text{B}.
\end{aligned}
\end{equation}

The objective minimizes a normalized misclassification loss plus a complexity penalty on the number of active branch nodes.
The routing constraints enforce that each observation is assigned to exactly one leaf, consistent with the split decisions encoded in~$a_{jt}$ and~$\tau_t$, using the $\delta$ slack and big-$M$ constants $M_{\mathrm{L}} = 1$ and $M_{\mathrm{R}} = 1 + \delta$ described above (and in Table~\ref{tab:parameters_constants}).

At an inactive branch node ($d_m = 0$), $\bm{a}_m = \bm{0}$ and $\tau_m = 0$ at the optimum.
The $d_m$ multiplier then zeros out the $\delta$ slack and the right-branch constraint reduces to $0 \geq 0$.
Together with the $+M_{\mathrm{L}}(1 - d_m)$ left-branch correction from above, this routes all samples right through the node.

OCT-B modifies only the objective and a subset of the constraints, as described in Section~\ref{sec:methodology}.

\section{OCT-B: Optimal Classification Trees with Bagging}
\label{sec:methodology}

We propose the Optimal Classification Tree with Bagging (OCT-B), a single decision tree trained to minimize average misclassification loss over multiple bootstrap samples.
The aim is an interpretable tree-based model that improves upon OCT in out-of-sample accuracy by incorporating bagging into the training objective.
A trade-off is that OCT-B requires more computation than OCT, though this cost is expected to become less significant as computing power continues to improve.

\begin{figure}[ht]
    \centering
    \captionsetup{width=0.8\textwidth}
    \includegraphics[width=0.8\textwidth]{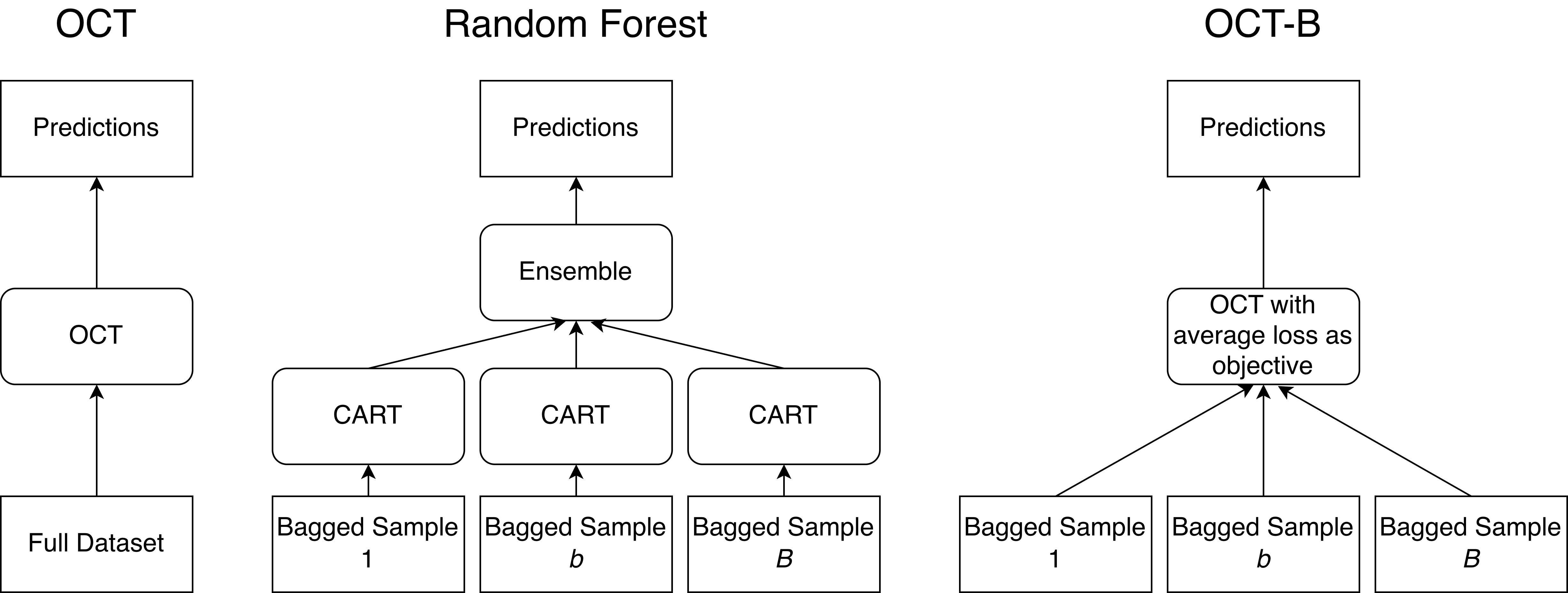}
    \caption{Structural comparison of OCT, the random forest, and OCT-B. OCT trains a single tree on the original data. The random forest trains $B$ separate trees on bootstrap samples. OCT-B trains a single tree whose objective averages over~$B$ bootstrap samples.}
    \label{fig:oct_rf_comparison}
\end{figure}

Figure~\ref{fig:oct_rf_comparison} illustrates the structural differences among OCT, the random forest, and OCT-B.

\subsection{Variables and Objective Function}
\label{subsec:octb_objective}

We construct $B$ bootstrap samples $\bm{X}^{(b)} \in \mathbb{R}^{n \times p}$ and~$\bm{y}^{(b)} \in \{1,\ldots,K\}^n$ by drawing $n$ observations from $\mathcal{D}$ with replacement, the same sampling scheme used by the random forest, where $b = 1, \ldots, B$ indexes the bootstrap samples.
We write $\bm{x}_i^{(b)}$ and $y_i^{(b)}$ for the $i$-th feature vector and label of bag $b$.
The bag-indexed signed label encoding is $Y_{ik}^{(b)} = +1$ if $y_i^{(b)} = k$ and $-1$ otherwise.
The baseline misclassification count for bag $b$ is $\hat{L}^{(b)} = n - \max_k \sum_{i=1}^n \mathbf{1}(y_i^{(b)} = k)$, the analogue of $\hat{L}$.

OCT-B introduces a bag-indexed analogue of each per-observation OCT variable alongside the original OCT variables.
The binary routing variable $z_{it}^{(b)} \in \{0,1\}$ equals one if observation $i$ of bag $b$ is assigned to leaf $t$ and zero otherwise.
The continuous accounting variables $N_{kt}^{(b)} \ge 0$ and $N_t^{(b)} \ge 0$ count the class-$k$ observations and total observations of bag $b$ routed to leaf $t$, and $L_t^{(b)} \ge 0$ is the misclassification count at leaf $t$ on bag $b$.
The un-superscripted $N_{kt}$ retains its OCT meaning as the class-$k$ original-data count at leaf $t$ and enters the argmax constraint that ties $c_{kt}$ to the original-data majority class (Section~\ref{subsec:octb_shared_c}).

The OCT-B objective modifies Eq.~\eqref{eq:oct} by replacing the single-sample loss with the average normalized loss across all~$B$ bootstrap datasets
\begin{equation} \label{eq:single_tree_rf_oct_objective}
    \min \left( \frac{1}{B} \sum_{b=1}^B \frac{1}{\hat{L}^{(b)}} \sum_{t \in \mathcal{T}_\text{L}} L_t^{(b)} \right) + \alpha \sum_{t \in \mathcal{T}_\text{B}} d_t.
\end{equation}

The tree structure ($a_{jt}, d_t, \tau_t$), the original-data routing ($z_{it}, \ell_t$), and the leaf-class indicator $c_{kt}$ are all shared across bags (no bag superscript), so the same tree and the same leaf labels are used for every bag.
The original-data routing $z_{it}, \ell_t$ serves two roles: enforcing the minimum-leaf-size constraint $N_\mathrm{min}$ on the original training data (rather than per bag), and determining the original-data class counts $N_{kt}$ used by the argmax constraint of Section~\ref{subsec:octb_shared_c}.

This choice of a shared $c_{kt}$ is what makes the OCT-B objective a Monte Carlo estimate of the bootstrap expected deployed loss.
A Monte Carlo estimate of $\mathbb{E}[f(\mathcal{D})]$ averages a fixed function $f$ over i.i.d.\ draws of $\mathcal{D}$.
The bootstrap construction supplies the i.i.d.\ draws, since each $\mathcal{D}^{(b)}$ is sampled from $\hat{\mathcal{P}}_n^n$.
What remains is that the per-bag summand $(1/\hat{L}^{(b)})\sum_t L_t^{(b)}$ equal the deployed tree's normalized loss on $\mathcal{D}^{(b)}$.
Sharing $c_{kt}$ and tying it to the original-data majority makes this hold because $c_{kt}$ then represents the single class label that the deployed tree assigns to leaf $t$, so measuring the per-bag loss against this $c_{kt}$ yields exactly the loss the deployed tree incurs on bag $b$ (formalized in Section~\ref{subsec:octb_shared_c}, which also shows why a bag-indexed alternative $c_{kt}^{(b)}$ would fail).
The OCT-B objective is therefore a Monte Carlo estimate of $\mathbb{E}_{\mathcal{D}^{(b)} \sim \hat{\mathcal{P}}_n^n}[\text{deployed loss of } T \text{ on } \mathcal{D}^{(b)}]$, the approximation Proposition~\ref{prop:bootstrap_approximation} requires.

A further design choice concerns the minimum-leaf-size constraint $N_\mathrm{min}$. Applying $N_\mathrm{min}$ per bag would require every bag to satisfy a separate leaf-size constraint, which bootstrap variance can easily break and which has no counterpart at deployment. We instead enforce $N_\mathrm{min}$ on the \emph{original} training data: the original-data routing variables $z_{it}, \ell_t$ from OCT are retained alongside the bag-indexed routing $z_{it}^{(b)}$, and the constraint $\sum_i z_{it} \geq N_\mathrm{min} \, \ell_t$ acts on the original sample. This makes the leaf-size guarantee robust to bootstrap variance and matches what the deployed tree will see at test time.

\subsection{Aligning the Per-Bag Loss with the Deployed Loss}
\label{subsec:octb_shared_c}

At deployment, the OCT-B tree carries one class label per leaf, so the training objective should measure, for each bag, the loss the deployed tree incurs on that bag's data, averaged across bags. We achieve this through two coordinated design choices: a single shared $c_{kt}$ tied to the original-data majority (Section~\ref{subsubsec:shared_c_design}), and a weaker upper bound $L_t^{(b)} \leq N_t^{(b)}$ that avoids collision with the new shared-label lower bound (Section~\ref{subsubsec:drop_upper_bound}). At the integer optimum, each $L_t^{(b)}$ then equals the deployed loss the tree incurs on bag $b$ at leaf $t$, as required.

\subsubsection{The shared \texorpdfstring{$c_{kt}$}{c\_kt} design}
\label{subsubsec:shared_c_design}

OCT-B uses a single, shared leaf-class indicator $c_{kt}$ per leaf and ties it to the original-data majority class via a big-$M$ argmax constraint.
The shared $c_{kt}$ has no bag superscript, so the deployed label at each leaf is a function of the tree structure alone: routing the original training data through the tree determines a class count at each leaf, and the leaf's deployed label is the maximizer of that count.
This encodes the deployment requirement stated above (one tree carrying one label per leaf) directly as a constraint in the MIP.

Given a fixed tree structure~$({\bm a}, {\bm d}, {\bm\tau})$, let~$N_{kt}$ denote the number of class-$k$ original training observations routed to leaf~$t$ by that tree,
\begin{equation} \label{eq:N_kt_orig}
    N_{kt} = \tfrac{1}{2}\sum_{i=1}^n (1+Y_{ik})\,z_{it}, \quad k=1,\ldots,K,\; \forall t\in\mathcal{T}_\text{L}.
\end{equation}
Note that $N_{kt}$ counts only original training observations: both the routing variable $z_{it}$ and the labels $Y_{ik}$ are original-data quantities, so none of the bootstrap samples $\mathcal{D}^{(b)}$ enter into $N_{kt}$ or the argmax that determines $c_{kt}$. The bags appear separately in the per-bag counts $N_{kt}^{(b)}$ that drive the bag-loss linearization in Eq.~\eqref{eq:loss_lower_bound} below.

We enforce that $c_{kt} = 1$ implies $k$ is a maximizer of $N_{k't}$ over the class index $k'$ via the family of big-$M$ inequalities
\begin{equation} \label{eq:argmax}
    N_{k't} - N_{kt} \leq n\,(1 - c_{kt}), \quad \forall k, k' = 1,\ldots,K,\; \forall t \in \mathcal{T}_\text{L},
\end{equation}
together with the budget constraint $\sum_{k=1}^K c_{kt} = \ell_t$ inherited from OCT, which forces exactly one class to be selected per active leaf and none at inactive leaves.

To see why this pair encodes the argmax condition $c_{kt} = 1 \Rightarrow k \in \arg\max_{k'} N_{k't}$, fix the pair $(k, t)$ and read Eq.~\eqref{eq:argmax} as $k'$ ranges over $\{1,\ldots,K\}$.
When $c_{kt} = 1$, the right-hand side is zero, and the family collapses to $N_{kt} \geq N_{k't}$ for every $k'$. This is the statement that $k$ achieves the maximum of $N_{\cdot, t}$ over the class index.
When $c_{kt} = 0$, the right-hand side is $n$. Since $N_{k't} \leq n$ and $N_{kt} \geq 0$, the difference $N_{k't} - N_{kt}$ is at most $n$ for any tree, so the family is trivially satisfied and imposes no restriction on $k$.
The big-$M$ value $M = n$ is therefore exactly tight: it switches the maximizer condition off whenever $c_{kt} = 0$ and switches it on whenever $c_{kt} = 1$.
Combined with the budget constraint $\sum_k c_{kt} = \ell_t$, exactly one class is selected per active leaf, and that class must be a maximizer of $N_{\cdot, t}$ over the class index.
Ties in original-data majority are resolved arbitrarily: any maximizing $k$ is feasible, and the optimizer picks among them based on the downstream effect on bag losses.

The leaf-loss linearization then references the shared~$c_{kt}$
\begin{equation} \label{eq:loss_lower_bound}
    L_t^{(b)} \geq N_t^{(b)} - N_{kt}^{(b)} - n\,(1 - c_{kt}), \quad \forall k = 1,\ldots,K,\; \forall t \in \mathcal{T}_\text{L},\; b = 1,\ldots,B.
\end{equation}
For the chosen class $k^*$ (with~$c_{k^*,t} = 1$), Eq.~\eqref{eq:loss_lower_bound} binds at~$L_t^{(b)} \geq N_t^{(b)} - N_{k^*,t}^{(b)}$, which is exactly the deployed loss on bag $b$ at leaf $t$.
For every other class, the slack term $-n(1 - c_{kt}) = -n$ makes the bound trivially satisfied because $N_t^{(b)} - N_{kt}^{(b)} \leq N_t^{(b)} \leq n$.
Combined with~$L_t^{(b)} \geq 0$ and the objective's incentive to minimize $L_t^{(b)}$, the optimizer drives $L_t^{(b)}$ to exactly the deployed loss at the integer optimum.

\paragraph{Why a bag-indexed alternative fails.}
The natural alternative would be a bag-indexed $c_{kt}^{(b)}$, a separate binary variable for each (class, leaf, bag) triple, and it would violate the design requirement structurally.
The per-bag loss linearization $L_t^{(b)} \geq N_t^{(b)} - N_{kt}^{(b)} - n(1 - c_{kt}^{(b)})$ and the per-bag budget $\sum_k c_{kt}^{(b)} = \ell_t^{(b)}$ both reference only bag $b$'s indicators, so no constraint ties $c_{kt}^{(b)}$ to $c_{kt}^{(b')}$ across bags.
The optimizer would set each $c_{kt}^{(b)}$ independently to the bag-$b$ majority class, collapsing each per-bag loss to $L_t^{(b)} = N_t^{(b)} - \max_k N_{kt}^{(b)}$.
This bag-optimal loss is strictly less than the deployed loss the tree actually incurs whenever a bag's leaf-majority differs from the original-data majority, which happens routinely under bootstrap variance.
For example, a leaf with original-data class distribution $(60\%\,A, 40\%\,B)$ might see bag-1 majority $A$ but bag-2 majority $B$, letting the bag-2 loss be measured against $B$ even though the deployed tree always predicts $A$ at that leaf.
The training objective would then strictly under-estimate the deployed loss, breaking the approximation argument in Section~\ref{sec:theory}.

\subsubsection{Replacing the OCT upper bound}
\label{subsubsec:drop_upper_bound}

We replace the tight symmetric upper bound $L_t^{(b)} \leq N_t^{(b)} - N_{kt}^{(b)} + n\,c_{kt}$ that appears in the OCT formulation with the weaker valid inequality $L_t^{(b)} \leq N_t^{(b)}$.
The OCT bound itself cannot be carried into OCT-B without rendering the formulation infeasible, as we show below.
That bound is derived assuming $c$ is the leaf-majority class within whatever data the loss is summed over.
In OCT, the upper and lower bounds reference the same counts, so the lower bound binds at the leaf-majority class and the upper bound from any other class is automatically slack.
In OCT-B, the deployed label $c_{kt}$ is tied to the \emph{original}-data majority, but the per-bag counts $N_{kt}^{(b)}$ live on a different dataset.
Bootstrap variance can make a bag's leaf-majority class differ from the original-data majority, in which case the upper bound collides with the lower bound.

To see the collision concretely, let $k^*$ denote the original-data majority class at leaf $t$, so $c_{k^*, t} = 1$ and $c_{kt} = 0$ for every $k \neq k^*$.
Suppose at bag $b$ some other class $k \neq k^*$ has $N_{kt}^{(b)} > N_{k^*, t}^{(b)}$.
Plugging $k = k^*$ into the lower bound in Eq.~\eqref{eq:loss_lower_bound} makes the slack term $-n(1 - c_{k^*, t})$ vanish, leaving
\[ L_t^{(b)} \geq N_t^{(b)} - N_{k^*, t}^{(b)}. \]
Plugging $k$ into the hypothetical upper bound makes the slack term $n\, c_{kt}$ vanish similarly, leaving
\[ L_t^{(b)} \leq N_t^{(b)} - N_{kt}^{(b)}. \]
Combining the two gives $N_t^{(b)} - N_{kt}^{(b)} \geq L_t^{(b)} \geq N_t^{(b)} - N_{k^*, t}^{(b)}$, which requires $N_{k^*, t}^{(b)} \geq N_{kt}^{(b)}$.
This contradicts our assumption $N_{kt}^{(b)} > N_{k^*, t}^{(b)}$, so no value of $L_t^{(b)}$ satisfies both bounds and the formulation becomes infeasible.

Replacing the tight bound with the weaker $L_t^{(b)} \leq N_t^{(b)}$ is correct because the objective minimizes $L_t^{(b)}$, so the integer optimum still binds the loss to the lower bound.
The weaker inequality is kept rather than dropped entirely to recover some of the LP-relaxation tightening that the original two-sided bound provided.

\subsection{Complete OCT-B Formulation}
\label{subsec:octb_complete}

Combining all components described above, the complete OCT-B formulation is

\begin{equation} \label{eq:oct_b}
\begin{aligned}
\min \quad & \left( \frac{1}{B} \sum_{b=1}^B \frac{1}{\hat{L}^{(b)}} \sum_{t \in \mathcal{T}_\text{L}} L_t^{(b)} \right) + \alpha \sum_{t \in \mathcal{T}_\text{B}} d_t \\[4pt]
\text{s.t.} \quad
& L_t^{(b)} \geq N_t^{(b)} - N_{kt}^{(b)} - n(1 - c_{kt}), && k=1,\ldots,K,\; \forall t\in\mathcal{T}_\text{L},\; b=1,\ldots,B, \\
& L_t^{(b)} \leq N_t^{(b)}, && \forall t\in\mathcal{T}_\text{L},\; b=1,\ldots,B, \\
& L_t^{(b)} \geq 0, && \forall t\in\mathcal{T}_\text{L},\; b=1,\ldots,B, \\
& N_{kt}^{(b)} = \tfrac{1}{2}\sum_{i=1}^n (1+Y_{ik}^{(b)})\,z_{it}^{(b)}, && k=1,\ldots,K,\; \forall t\in\mathcal{T}_\text{L},\; b=1,\ldots,B, \\
& N_t^{(b)} = \sum_{i=1}^n z_{it}^{(b)}, && \forall t\in\mathcal{T}_\text{L},\; b=1,\ldots,B, \\[3pt]
& N_{kt} = \tfrac{1}{2}\sum_{i=1}^n (1+Y_{ik})\,z_{it}, && k=1,\ldots,K,\; \forall t\in\mathcal{T}_\text{L}, \\
& N_{k't} - N_{kt} \leq n\,(1 - c_{kt}), && k, k' = 1,\ldots,K,\; \forall t\in\mathcal{T}_\text{L}, \\
& \sum_{k=1}^K c_{kt} = \ell_t, && \forall t\in\mathcal{T}_\text{L}, \\[3pt]
& \bm{a}_m^\top \bm{x}_i^{(b)} \geq \tau_m + d_m \delta - M_{\mathrm{R}}(1-z_{it}^{(b)}), && i=1,\ldots,n,\; b=1,\ldots,B,\; \forall t \in \mathcal{T}_\text{L},\; \forall m \in A_\text{R}(t), \\
& \bm{a}_m^\top \bm{x}_i^{(b)} + M_{\mathrm{L}}(1-d_m)
  \leq \tau_m + M_{\mathrm{L}}(1-z_{it}^{(b)}), && i=1,\ldots,n,\; b=1,\ldots,B,\; \forall t \in \mathcal{T}_\text{L},\; \forall m \in A_\text{L}(t), \\
& \sum_{t \in \mathcal{T}_\text{L}} z_{it}^{(b)} = 1, && i=1,\ldots,n,\; b=1,\ldots,B, \\[3pt]
& \sum_{t \in \mathcal{T}_\text{L}} z_{it} = 1, && i=1,\ldots,n, \\
& \bm{a}_m^\top \bm{x}_i \geq \tau_m + d_m \delta - M_{\mathrm{R}}(1 - z_{it}), && i=1,\ldots,n,\; \forall t \in \mathcal{T}_\text{L},\; \forall m \in A_\text{R}(t), \\
& \bm{a}_m^\top \bm{x}_i + M_{\mathrm{L}}(1-d_m) \leq \tau_m + M_{\mathrm{L}}(1-z_{it}), && i=1,\ldots,n,\; \forall t \in \mathcal{T}_\text{L},\; \forall m \in A_\text{L}(t), \\
& z_{it} \leq \ell_t, && i=1,\ldots,n,\; \forall t\in\mathcal{T}_\text{L}, \\
& \sum_{i=1}^n z_{it} \geq N_\text{min}\,\ell_t, && \forall t\in\mathcal{T}_\text{L}, \\[3pt]
& \sum_{j=1}^p a_{jt} = d_t, && \forall t\in\mathcal{T}_\text{B}, \\
& 0 \leq \tau_t \leq d_t, && \forall t\in\mathcal{T}_\text{B}, \\
& d_t \leq d_{P(t)}, && \forall t\in\mathcal{T}_\text{B}\setminus\{1\}, \\[3pt]
& z_{it}^{(b)} \in \{0,1\}, && \forall i,t,b, \\
& z_{it}, \ell_t, c_{kt} \in \{0,1\}, && i=1,\ldots,n,\; k=1,\ldots,K,\; \forall t\in\mathcal{T}_\text{L}, \\
& a_{jt}, d_t \in \{0,1\}, && j=1,\ldots,p,\; \forall t\in\mathcal{T}_\text{B}.
\end{aligned}
\end{equation}
Here $M_{\mathrm{L}} = 1$ and~$M_{\mathrm{R}} = 1 + \delta$ are the left- and right-branch big-$M$ constants (see Table~\ref{tab:parameters_constants}), $\delta$ is taken as half the smallest non-zero gap between adjacent feature values, and $\tau_t$ is continuous on $[0,1]$.
An optimum can always be realized with $\tau_t$ at a midpoint between adjacent unique values of the chosen feature.
The Benders decomposition in Section~\ref{sec:computational} enforces this discretization explicitly so that its optimality cuts target a finite set of tree configurations.
At test time, prediction routes a test point $\bm{x}$ via~$\bm{a}_t^\top \bm{x} \leq \tau_t \Rightarrow$ left and~$\bm{a}_t^\top \bm{x} > \tau_t \Rightarrow$ right, identical to CART's convention, and exactly the rule the optimization saw on training data.

\section{Computational Techniques for Scalability}
\label{sec:computational}

The OCT-B formulation in Eq.~\eqref{eq:oct_b} contains $O(n \cdot |\mathcal{T}_\text{L}| \cdot B)$ binary routing variables, which becomes computationally expensive as~$B$ grows.
We describe a Benders decomposition approach that avoids instantiating these variables while provably solving the same optimization problem.
We also describe several techniques that improve convergence in practice.

\subsection{OCT Warm Start}
\label{subsec:oct_warmstart}

We initialize the MIP solver with a feasible solution obtained by first solving the OCT formulation Eq.~\eqref{eq:oct} on the original (non-bootstrapped) dataset $\mathcal{D}$ with the same maximum depth $D$ and minimum samples per leaf $N_\text{min}$ as the OCT-B model.
OCT itself is warm-started by CART (Section~\ref{subsec:oct}).
By Proposition~\ref{prop:feasibility}, the OCT optimum is feasible for OCT-B, so its tree-structure variables $a_{jt}$, $d_t$, and $\tau_t$ provide a feasible starting point.
For the Benders master problem (Section~\ref{subsec:benders}), which discretizes $\tau_t$, OCT's split thresholds are additionally rounded to the nearest member of $\Theta_j$ to set the threshold-selector binaries $\theta_{jtk}$ (Section~\ref{subsubsec:threshold_discretization}).

The warm start provides several benefits.
It gives the solver an incumbent solution immediately, which enables pruning of the branch-and-bound tree.
It also provides a tight initial upper bound on the OCT-B objective, no worse than $J_\mathrm{OCT\text{-}B}(T^*_\mathrm{OCT})$ by Proposition~\ref{prop:feasibility}. This helps the solver focus on promising regions.
The cost of solving OCT once is typically small relative to OCT-B, since OCT has no per-bag variables, and is offset by faster OCT-B convergence.

\subsection{Benders Decomposition}
\label{subsec:benders}

The variables in the OCT-B formulation of Eq.~\eqref{eq:oct_b} fall naturally into two groups.
The first group describes the tree itself: the split variables $a_{jt}$, the activation flags $d_t$, the threshold selectors that will determine $\tau_t$, the original-data routing $z_{it}, \ell_t$, and the shared leaf label $c_{kt}$.
The second group is the per-bag accounting: the bag-indexed routing $z_{it}^{(b)}$, the bag class and total counts $N_{kt}^{(b)}, N_t^{(b)}$, and the bag-indexed loss $L_t^{(b)}$.
The first group is what the optimizer actually chooses.
The second group is forced by the constraints in Eq.~\eqref{eq:oct_b} to agree with the tree, so once the tree structure is fixed no further choice remains over it.

Benders decomposition exploits this structure by translating Eq.~\eqref{eq:oct_b} into a two-piece form.
A \emph{master problem} keeps the tree-structure variables, drops every bag-indexed variable along with every constraint that references one, and replaces the bag-indexed contribution to the objective with a single scalar variable $\eta$ standing in for the average normalized bagged loss $\mathcal{L}(\bm a, \bm d, \bm\tau)$ defined later in Eq.~\eqref{eq:subproblem_loss}.
The master also drops the shared leaf label $c_{kt}$, because the original-data majority class can be read off directly once a tree is fixed.
The master's objective is then $\eta + \alpha \sum_t d_t$, which matches the OCT-B objective whenever $\eta$ equals the true bagged loss.

A \emph{subproblem} takes a candidate tree $(\hat{\bm a}, \hat{\bm d}, \hat{\bm\tau})$ proposed by the master, routes each bag's observations through it, applies the argmax leaf-labeling rule from Section~\ref{subsec:octb_shared_c}, and returns the value $\mathcal{L}(\hat{\bm a}, \hat{\bm d}, \hat{\bm\tau})$ as a closed-form scalar.
There is no optimization in the subproblem.
The per-bag variables and the leaf labels that Eq.~\eqref{eq:oct_b} would have optimized over are simply computed.

The two pieces communicate through \emph{Benders cuts}.
Each time the subproblem evaluates a candidate tree, the master records a linear constraint stating that whenever the master returns to that same tree, $\eta$ must be at least the loss the subproblem just computed.
The cuts accumulate, $\eta$ is bounded from below by an increasing collection of true losses, and the master's lower bound on the OCT-B objective tightens.
The procedure converges when the master finds a tree at which $\eta$ already equals the subproblem's evaluated loss.
At that point no new cut would tighten anything, and the master's solution is provably the OCT-B optimum.

In practice, the master is solved a single time using branch-and-bound, not as a sequence of full re-solves.
Whenever the solver finds an integer-feasible candidate tree during its search, a callback is triggered that (1) hands the candidate to the subproblem, (2) compares the subproblem-evaluated loss to the master's current $\eta$, and (3) adds a Benders cut as a lazy constraint if $\eta$ underestimates the loss. A \emph{lazy constraint} is a constraint added to the solver during the branch-and-bound search rather than included in the original problem statement.
The solver respects every added cut for the remainder of the search, and termination occurs at the first integer-feasible candidate at which no new cut is needed.

The next four subsections specify, in order, the discretization of the threshold variables that the cuts rely on to be well-posed, the master problem, the subproblem, and the cuts.

\subsubsection{Threshold Discretization}
\label{subsubsec:threshold_discretization}

The Benders cuts developed in Section~\ref{subsubsec:cuts} below operate on a finite set of tree configurations.
To enable this, we replace the continuous threshold variables $\tau_t \in [0,1]$ of the standard OCT formulation with binary selectors over a precomputed set of midpoints.
The precise reason a finite tree space is needed is explained at the end of Section~\ref{subsubsec:cuts}, after the cut formula is on the page.

To define the discrete thresholds, we proceed as follows.
Let~$v_1^{(j)} < v_2^{(j)} < \cdots < v_{m_j}^{(j)}$ denote the sorted unique values of feature $j$ across all observations.
The set of candidate thresholds for feature $j$ is $\Theta_j = \{(v_k^{(j)} + v_{k+1}^{(j)})/2 : k = 1, \ldots, m_j - 1\}$, consisting of midpoints between adjacent distinct feature values. The cardinality $|\Theta_j|$ is therefore $m_j - 1$.
We introduce binary variables $\theta_{jtk} \in \{0,1\}$ indicating whether threshold~$k$ is selected for feature~$j$ at node~$t$,
\begin{equation} \label{eq:theta_sum}
\sum_{k=1}^{|\Theta_j|} \theta_{jtk} = a_{jt}, \quad \forall j,\, \forall t \in \mathcal{T}_\text{B}.
\end{equation}
Let~$\theta_j^{(k)}$ denote the~$k$th element of~$\Theta_j$.
The threshold variable is then defined as
\begin{equation} \label{eq:tau_theta}
\tau_t = \sum_{j=1}^p \sum_{k=1}^{|\Theta_j|} \theta_j^{(k)} \cdot \theta_{jtk}, \quad \forall t \in \mathcal{T}_\text{B}.
\end{equation}
This discretization increases the number of binary variables to~$O(\sum_j |\Theta_j| \cdot |\mathcal{T}_\text{B}|)$, but it ensures that Benders cuts eliminate discrete regions of the search space rather than continuous points.
The discretization is without loss of optimality because an optimal tree can always be found with thresholds at midpoints between adjacent data values.

\subsubsection{Master Problem}
\label{subsubsec:master}

The master problem optimizes over tree structure variables and original-sample routing while using a lower bound~$\eta$ on the normalized bagged loss
\begin{equation} \label{eq:master}
\begin{aligned}
\min \quad & \eta + \alpha \sum_{t \in \mathcal{T}_\text{B}} d_t \\[4pt]
\text{s.t.} \quad
& \sum_{j=1}^p a_{jt} = d_t, && \forall t \in \mathcal{T}_\text{B}, \\
& 0 \leq \tau_t \leq d_t, && \forall t \in \mathcal{T}_\text{B}, \\
& d_t \leq d_{P(t)}, && \forall t \in \mathcal{T}_\text{B} \setminus \{1\}, \\[3pt]
& \sum_{t \in \mathcal{T}_\text{L}} z_{it} = 1, && i=1,\ldots,n, \\
& \bm{a}_m^\top \bm{x}_i \geq \tau_m + d_m \delta - M_{\mathrm{R}}(1 - z_{it}), && \forall t \in \mathcal{T}_\text{L},\; \forall m \in A_\text{R}(t),\; i=1,\ldots,n, \\
& \bm{a}_m^\top \bm{x}_i + M_{\mathrm{L}}(1 - d_m) \leq \tau_m + M_{\mathrm{L}}(1 - z_{it}), && \forall t \in \mathcal{T}_\text{L},\; \forall m \in A_\text{L}(t),\; i=1,\ldots,n, \\
& z_{it} \leq \ell_t, && i=1,\ldots,n,\; \forall t \in \mathcal{T}_\text{L}, \\
& \sum_{i=1}^n z_{it} \geq N_\text{min}\,\ell_t, && \forall t \in \mathcal{T}_\text{L}, \\[3pt]
& a_{jt},\, d_t \in \{0,1\}, && j=1,\ldots,p,\; \forall t \in \mathcal{T}_\text{B}, \\
& z_{it},\, \ell_t \in \{0,1\}, && i=1,\ldots,n,\; \forall t \in \mathcal{T}_\text{L}, \\
& \eta \geq 0,
\end{aligned}
\end{equation}
along with the threshold discretization constraints Eq.~\eqref{eq:theta_sum} and Eq.~\eqref{eq:tau_theta} from Section~\ref{subsubsec:threshold_discretization}.
The master problem contains $O(p \cdot |\mathcal{T}_\text{B}|)$ binary variables for tree structure, $O(\sum_j |\Theta_j| \cdot |\mathcal{T}_\text{B}|)$ binary variables for threshold selection, and $O(n \cdot |\mathcal{T}_\text{L}|)$ binary routing variables for the original samples, all independent of~$B$.
The variables that scale with~$B$ are the per-bag routing variables $z_{it}^{(b)}$ from Eq.~\eqref{eq:oct_b}, and these are exactly what the Benders decomposition eliminates: by computing the per-bag loss analytically in the subproblem, the master needs no per-bag routing variables.
The original-sample routing variables $z_{it}$, $\ell_t$, and the minimum leaf size constraint $\sum_i z_{it} \geq N_\text{min}\,\ell_t$ from Eq.~\eqref{eq:oct_b} are retained in the master because they multiply only by~$1$ rather than~$B$, and keeping them allows $N_\text{min}$ to be enforced structurally at every node of the branch-and-bound tree rather than only at integer-feasible solutions.

\subsubsection{Subproblem and Analytical Evaluation}
\label{subsubsec:subproblem}

Given a candidate tree structure $(\hat{\bm{a}}, \hat{\bm{d}}, \hat{\bm{\tau}})$ from the master problem, the subproblem computes the true normalized bagged loss.
For a fixed tree, routing each observation is deterministic: starting at the root, observation $i$ follows the left branch at node $t$ if~$x_{ij^*(t)} \leq \hat{\tau}_t$, where~$j^*(t)$ is the feature selected at node $t$ (i.e., $\hat{a}_{j^*(t),t} = 1$), and follows the right branch otherwise.
This routing can be computed in~$O(n \cdot D)$ time per bag, where~$D$ is tree depth.

Once all observations are routed to leaves, the leaf labels and per-bag losses are determined.
The leaf labels follow the original-data majority rule from Section~\ref{subsec:octb_shared_c}: for each leaf $t$, route the~$n$ original training observations through the candidate tree and compute $c^*_t = \arg\max_k N_{kt}$, where~$N_{kt}$ is the number of class-$k$ original observations at leaf $t$.
This yields a single class label per leaf shared across all bags, matching the tree.
Let~$\mathcal{I}_t^{(b)}$ denote the set of observations from bag $b$ assigned to leaf $t$.
The misclassification count at leaf $t$ on bag $b$ is then $L_t^{(b)} = |\mathcal{I}_t^{(b)}| - |\{i \in \mathcal{I}_t^{(b)} : y_i^{(b)} = c^*_t\}|$, and the total normalized loss is
\begin{equation} \label{eq:subproblem_loss}
\mathcal{L}(\hat{\bm{a}}, \hat{\bm{d}}, \hat{\bm{\tau}}) = \frac{1}{B} \sum_{b=1}^B \frac{1}{\hat{L}^{(b)}} \sum_{t \in \mathcal{T}_\text{L}} L_t^{(b)}.
\end{equation}
The subproblem requires one $O(n \cdot D)$ pass to route the original data and compute $c^*_t$, then one $O(n \cdot D \cdot B)$ pass to route the bag data. Total time is $O(n \cdot D \cdot B)$ with no optimization involved.

\subsubsection{Benders Cuts}
\label{subsubsec:cuts}

A Benders cut is a linear constraint on the master variables that records what the subproblem learned about a specific candidate tree.
Suppose the subproblem evaluates a candidate $(\hat{\bm a}, \hat{\bm d}, \hat{\bm\tau})$ and returns its true loss $\hat{\mathcal{L}} := \mathcal{L}(\hat{\bm a}, \hat{\bm d}, \hat{\bm\tau})$.
We want the master to remember the following: whenever the master variables again describe the same tree, $\eta$ must be at least $\hat{\mathcal{L}}$.
Constructing the cut requires a way to detect, using only master variables, when the master has returned to that exact tree.

We use two sets for this detection.
The set of active threshold selectors $\hat{\Theta} = \{(j,t,k) : \hat{\theta}_{jtk} = 1\}$ says, at each active branch node, which feature is used and at which midpoint threshold (Section~\ref{subsubsec:threshold_discretization}).
The set of inactive branch nodes $\mathcal{U} = \{t \in \mathcal{T}_\text{B} : \hat{d}_t = 0\}$ says which branch nodes do not split.
If the master variables agree with the candidate on both sets, the master has reproduced the same tree.

The Benders cut is
\begin{equation} \label{eq:benders_cut}
\eta \geq \hat{\mathcal{L}} \left( 1 - |\hat{\Theta}| + \sum_{(j,t,k) \in \hat{\Theta}} \theta_{jtk} \right) - \hat{\mathcal{L}} \sum_{t \in \mathcal{U}} d_t.
\end{equation}
The right-hand side is engineered through two complementary switching indicators built from the master variables, multiplied by the candidate's loss and combined with the appropriate signs.

The bracket $1 - |\hat{\Theta}| + \sum_{(j,t,k) \in \hat{\Theta}} \theta_{jtk}$ is a \emph{match indicator} on the active-selector side.
The inner sum counts how many of the candidate's $|\hat{\Theta}|$ active selectors the master also sets to $1$, a number between $0$ and $|\hat{\Theta}|$.
Subtracting $|\hat{\Theta}|$ shifts the count to $0$ when every selector matches and to $-1, -2, \ldots$ as selectors drop off.
Adding $1$ shifts the maximum to $1$, so the bracket equals $1$ when every selector matches and falls by one unit per mismatch.
Multiplied by $\hat{\mathcal{L}}$, the first term of Eq.~\eqref{eq:benders_cut} therefore contributes the loss $\hat{\mathcal{L}}$ when every selector matches and a non-positive quantity as soon as any selector deviates.

The sum $\sum_{t \in \mathcal{U}} d_t$ is an \emph{activation indicator} on the inactive-node side.
It is $0$ when no node from $\mathcal{U}$ has been switched on in the master, and at least $1$ otherwise.
Multiplied by $-\hat{\mathcal{L}}$, the second term contributes $0$ when no inactive node has been activated and grows negative as previously inactive nodes are turned on.

Adding the two terms then yields $\hat{\mathcal{L}} \cdot 1 - \hat{\mathcal{L}} \cdot 0 = \hat{\mathcal{L}}$ when the master matches the candidate on both fingerprints, and a non-positive value as soon as the master deviates on either side. This is the conditional behaviour Eq.~\eqref{eq:benders_cut} was designed to produce.
The case analysis below verifies this accounting in detail.

\emph{Same tree.}
When every active threshold selector in the candidate has $\theta_{jtk} = 1$ in the master, the inner sum equals $|\hat{\Theta}|$ and the inner parentheses reduce to $1$, so the first term contributes $\hat{\mathcal{L}}$.
When every inactive node in the candidate remains inactive in the master, $d_t = 0$ for every $t \in \mathcal{U}$, so the second sum is zero and the second term drops out.
The cut then reads $\eta \geq \hat{\mathcal{L}}$, which is exactly the constraint we wanted to record.

\emph{Different tree.}
If any active threshold selector in $\hat{\Theta}$ is no longer set in the master, the inner sum is at most $|\hat{\Theta}| - 1$ and the bracket falls to $0$ or below, so the first term is non-positive.
If any branch node that was inactive in the candidate becomes active in the master, the second sum increases by at least one, so the second term is strictly negative.
In either situation the right-hand side of Eq.~\eqref{eq:benders_cut} is non-positive, and the cut reduces to $\eta \geq \text{(something} \leq 0\text{)}$, which is already implied by the master's $\eta \geq 0$ bound.
The cut therefore imposes nothing new on the master when the master has moved to a different tree.

Eq.~\eqref{eq:benders_cut} is an \emph{optimality cut}, a constraint that tightens the master's lower bound on the objective at a specific candidate rather than excluding any tree from the feasible region.
The bound on $\eta$ moves from the trivial $\eta \geq 0$ to $\eta \geq \hat{\mathcal{L}}$ whenever the master returns to the candidate, which is exactly the information the subproblem returned.
The master is therefore free to revisit the candidate tree, but cannot do so while claiming a loss below $\hat{\mathcal{L}}$.

Indexing the cut by $\hat{\Theta}$ rather than by the simpler active-feature set $\mathcal{S} = \{(j,t) : \hat{a}_{jt} = 1\}$ is necessary because $\mathcal{L}$ depends on the choice of threshold, not only on the choice of feature.
Two trees that select the same features but different thresholds can produce different losses. A cut indexed on $\mathcal{S}$ would therefore apply $\hat{\mathcal{L}}$ to every tree in that equivalence class, including ones the subproblem has not evaluated, and could thus falsely tighten $\eta$.

The same exact-matching structure of Eq.~\eqref{eq:benders_cut} is what makes the threshold discretization of Section~\ref{subsubsec:threshold_discretization} essential.
The match indicator can only reach $1$ when the master's $\theta_{jtk}$ values reproduce the candidate's exactly.
With the continuous threshold variables $\tau_t \in [0,1]$ of the standard OCT formulation, two trees that differ by an infinitesimal perturbation of one threshold would be formally distinct, and a cut at the candidate's $\hat{\tau}_t$ would not extend to its neighbours.
The solver's branch-and-bound search could then navigate to a nearby threshold where no cut applies, keep $\eta = 0$, and report an apparent optimum at a tree the subproblem has never evaluated.
Discretizing $\tau_t$ to a midpoint selected from the finite set $\Theta_j$ avoids this by reducing the search space to a finite collection of tree configurations, each addressable by a single cut.

The cuts are added during the master's branch-and-bound search via Gurobi's callback mechanism.
Whenever the solver finds an integer-feasible master solution with $\eta < \hat{\mathcal{L}}$, the callback adds Eq.~\eqref{eq:benders_cut} as a lazy constraint that the solver must respect from then on.
The solver enforces it from the moment it is added, but it is not part of the LP relaxation solved at every node of the search tree, only at integer-feasible candidates.
The lazy mechanism is the standard way to handle constraint families that are too large to enumerate upfront.
In OCT-B, the set of all possible Benders cuts is one per discrete tree structure, so generating them in advance is impractical, and they are added one at a time as the search encounters integer-feasible candidate trees.
The procedure terminates when the master finds an integer-feasible solution at which $\eta$ already equals the subproblem's evaluated loss.
At that point no new cut would tighten anything, and the solution is provably the OCT-B optimum.

With only the whole-tree cut of Eq.~\eqref{eq:benders_cut}, this equality is reached only on a \emph{return visit} to a previously evaluated tree.
At a first visit to a new tree $T$, no whole-tree cut binds at $T$: the cut keyed on $T$ does not exist yet, and every cut from a previously evaluated tree has non-positive right-hand side at $T$.
The master therefore picks $\eta = 0$, the subproblem returns $\hat{\mathcal{L}}_T > 0$, and a new cut is added.
At a return visit to a previously evaluated tree $A$, the cut keyed on $A$ already pins $\eta \geq \hat{\mathcal{L}}_A$ at $A$, so the master sets $\eta = \hat{\mathcal{L}}_A$ to minimize the objective.
The subproblem re-evaluates $A$ to the same $\hat{\mathcal{L}}_A$, the equality $\eta = \hat{\mathcal{L}}_A$ holds, and termination is triggered.
Once the subtree cuts of Section~\ref{subsec:subtree_cuts} are added, termination can also occur on a first visit to $T$ when accumulated subtree cuts from previously evaluated trees already pin $\eta \geq \hat{\mathcal{L}}_T$.
Branch-and-bound's incumbent and lower-bound machinery ensures that the terminating tree has the lowest OCT-B objective among all trees the search has reached.

\subsection{Subtree-Level Benders Cuts}
\label{subsec:subtree_cuts}

The whole-tree Benders cut Eq.~\eqref{eq:benders_cut} carries information about exactly one tree.
When the master moves to a tree that differs from the evaluated candidate by even a single split, the cut deactivates and contributes nothing.
A second evaluated candidate that happens to share most of its structure with the first produces a second, independent cut, and the master gains no benefit from the similarity.
We strengthen each evaluated tree's contribution by adding additional valid inequalities at the candidate, one per internal node, each binding on a larger equivalence class of trees than the whole-tree cut.

The idea is to look at the candidate tree one internal node at a time.
At each branch node $t$, the subtree rooted at $t$ classifies the samples that reach it through the splits above.
Consider a second tree that uses the same splits at every node from the root down through that subtree, meaning the same splits along the ancestor path and within the subtree itself. The same samples reach $t$ and are classified the same way in both trees, so the second tree's loss contribution from $t$'s subtree must equal the candidate's.
The rest of the second tree contributes nonnegative loss elsewhere.
The candidate's subtree loss is therefore a valid lower bound on the second tree's total loss, and this is what the subtree-level cut records.

For each branch node $t \in \mathcal{T}_\text{B}$, let $A(t)$ denote the nodes on the root-to-parent path of $t$ (with $A(1) = \emptyset$), $\mathcal{B}(t) \subseteq \mathcal{T}_\text{B}$ the branch nodes in the subtree rooted at $t$ (including $t$), and $\Lambda(t) \subseteq \mathcal{T}_\text{L}$ the leaves of that subtree.
The set $A(t) \cup \mathcal{B}(t)$ is exactly the collection of nodes whose splits determine which samples reach the subtree at $t$ and how they are classified there.
The normalized subtree loss contribution at the candidate tree $(\hat{\bm{a}}, \hat{\bm{d}}, \hat{\bm{\tau}})$ is
\begin{equation} \label{eq:subtree_loss}
    \mathcal{L}_t(\hat{\bm{a}}, \hat{\bm{d}}, \hat{\bm{\tau}}) = \frac{1}{B} \sum_{b=1}^B \frac{1}{\hat{L}^{(b)}} \sum_{\lambda \in \Lambda(t)} L_\lambda^{(b)},
\end{equation}
the restriction of the full normalized loss $\mathcal{L}$ from Eq.~\eqref{eq:subproblem_loss} to leaves of the subtree. It is computed in $O(n \cdot B)$ time from the same routing pass the subproblem already performs to evaluate $\mathcal{L}$.

The subtree-level Benders cut at node $t$ is
\begin{equation} \label{eq:subtree_cut}
\eta \geq \mathcal{L}_t(\hat{\bm{a}}, \hat{\bm{d}}, \hat{\bm{\tau}})
    \!\left( 1 - |\hat{\Theta}_t| + \sum_{(j,s,k) \in \hat{\Theta}_t} \theta_{jsk} \right)
    - \mathcal{L}_t(\hat{\bm{a}}, \hat{\bm{d}}, \hat{\bm{\tau}}) \sum_{s \in \mathcal{U}_t} d_s,
\end{equation}
where $\hat{\Theta}_t = \{(j,s,k) \in \hat{\Theta} : s \in A(t) \cup \mathcal{B}(t)\}$ and $\mathcal{U}_t = \{s \in A(t) \cup \mathcal{B}(t) : \hat{d}_s = 0\}$ are the restrictions of the candidate's active-selector and inactive-node sets to the ancestor-and-subtree nodes.
Eq.~\eqref{eq:subtree_cut} has the same two-term structure as the whole-tree cut Eq.~\eqref{eq:benders_cut}, with $\hat{\Theta}$, $\mathcal{U}$, and $\hat{\mathcal{L}}$ replaced by their subtree analogues $\hat{\Theta}_t$, $\mathcal{U}_t$, and $\mathcal{L}_t$.

The same case analysis applies as for the whole-tree cut.
When the master agrees with the candidate at every node in $A(t) \cup \mathcal{B}(t)$ (each active threshold selector matches, and each inactive node remains inactive), the right-hand side evaluates to $\mathcal{L}_t$, and the cut reads $\eta \geq \mathcal{L}_t$.
When the master differs from the candidate at any node in $A(t) \cup \mathcal{B}(t)$, the right-hand side falls to zero or below, and the cut is trivially satisfied by $\eta \geq 0$.

Using the ancestor-and-subtree set $A(t) \cup \mathcal{B}(t)$ rather than only the subtree's own nodes $\mathcal{B}(t)$ is essential because the samples reaching the subtree depend on the splits at all ancestors.
A cut indexed only on $\mathcal{B}(t)$ would bind on trees where the samples routed into the subtree differ from those in the candidate, and on those trees the subtree-loss contribution can be strictly less than $\mathcal{L}_t$. The cut would then be invalid.

At the root $t = 1$, $A(1) = \emptyset$ and $\mathcal{B}(1) = \mathcal{T}_\text{B}$, so $\hat{\Theta}_1 = \hat{\Theta}$ and $\mathcal{U}_1 = \mathcal{U}$, and Eq.~\eqref{eq:subtree_cut} reduces exactly to the whole-tree Benders cut Eq.~\eqref{eq:benders_cut}.
The root cut is therefore the original whole-tree cut.
Each of the $|\mathcal{T}_\text{B}| - 1$ non-root cuts binds on a combinatorially larger equivalence class of trees than the root cut does, at the cost of a proportionally larger master LP.

Adding Eq.~\eqref{eq:subtree_cut} for all $t \in \mathcal{T}_\text{B}$ produces up to $|\mathcal{T}_\text{B}|$ cuts per evaluated tree.
Two distinct subtree roots can occasionally yield identical cut content $(\hat{\Theta}_t, \mathcal{U}_t, \mathcal{L}_t)$, for instance when $\mathcal{L}_t = 0$ at a subtree where every routed sample is correctly classified, or when nested subtrees happen to share their active-theta sets and losses.
We deduplicate cuts within a single callback invocation by keeping a set of $(\hat{\Theta}_t, \mathcal{U}_t, \mathcal{L}_t)$ keys already added, so each unique cut is added at most once even if multiple subtree roots would generate it.

\subsection{Cut Management and Restarts}
\label{subsec:cut_management}

As optimization progresses, the number of Benders cuts grows with each integer solution evaluated.
Large numbers of cuts increase memory usage and slow down LP solves at each node of the branch-and-bound tree.
We implement a restart mechanism to manage cut pool size while retaining the most informative cuts.

When the number of cuts added in an iteration exceeds a threshold (default 500), the solver terminates, selects the strongest cuts for retention, and rebuilds the model.
We retain a fixed number of cuts (default 200) across restarts.
Cut strength is measured by the loss value attached to each cut: cuts with higher loss values are more constraining and more likely to be binding at the optimum.

The retained cuts are partitioned into two groups.
The strongest cuts (default 50) are added as regular constraints that participate in the LP relaxation at every node.
This ensures the LP bound reflects the information from previous iterations.
The remaining cuts are added as lazy constraints that are only enforced at integer solutions.
This partition balances LP tightness against LP solve time.

To ensure that information from previously retained cuts is not lost when they are not re-added in the current iteration, retained cuts remain eligible for selection at every restart, alongside cuts newly added by the callback.
The combined pool is then ranked and the top cuts are kept.
The warm start from the best known solution carries across restarts, so the solver does not lose progress.

\subsection{Summary of Techniques}
\label{subsec:techniques_summary}

Table~\ref{tab:convergence_techniques} summarizes the computational techniques and their effects, listed in the same order as the subsections above.
The Benders decomposition is the core algorithmic contribution that avoids instantiating $O(n \cdot |\mathcal{T}_\text{L}| \cdot B)$ routing variables.
The other techniques address practical challenges that arise from the decomposition or feed into its convergence.

\begin{table}[H]
\centering
\caption{Computational techniques for OCT-B scalability.}
\label{tab:convergence_techniques}
\begin{tabular}{lp{9cm}}
\toprule
\textbf{Technique} & \textbf{Effect} \\ \midrule
OCT warm start & Provides initial incumbent and upper bound (no worse than $J_\mathrm{OCT\text{-}B}(T^*_\mathrm{OCT})$ by Proposition~\ref{prop:feasibility}) \\
Benders decomposition & Eliminates the $O(n \cdot |\mathcal{T}_\text{L}| \cdot B)$ per-bag routing variables from the MIP while retaining the $O(n \cdot |\mathcal{T}_\text{L}|)$ original-sample routing variables that carry $N_\text{min}$ \\
Threshold discretization & Ensures cuts eliminate meaningful search regions \\
Subtree-level Benders cuts & Tightens LP with~$|\mathcal{T}_\text{B}|$ valid inequalities per evaluated tree \\
Cut management with restarts & Controls memory usage while retaining informative cuts \\
\bottomrule
\end{tabular}
\end{table}

\section{Theoretical Justification}
\label{sec:theory}

We provide two arguments for why OCT-B may achieve out-of-sample performance comparable to or better than OCT.

For a tree $T$ specified by $(\bm a, \bm d, \bm\tau)$, write the OCT-B objective evaluated at $T$ as
\begin{equation} \label{eq:J_octb}
    J_\mathrm{OCT\text{-}B}(T) = \frac{1}{B} \sum_{b=1}^B \frac{1}{\hat{L}^{(b)}} \sum_{t \in \mathcal{T}_\text{L}} L_t^{(b)}(T) + \alpha \sum_{t \in \mathcal{T}_\text{B}} d_t(T),
\end{equation}
where the per-bag losses $L_t^{(b)}(T)$ are the deployed losses obtained by routing $\mathcal{D}^{(b)}$ through $T$ under $T$'s original-data majority leaf labels.

\begin{proposition}[Feasibility and Dominance] \label{prop:feasibility}
Let~$T^*_\mathrm{OCT}$ denote the optimal OCT solution trained on $\mathcal{D}$, with tree variables $(\bm{a}^*_{jt}, d^*_t, \tau^*_t)$.
Then $T^*_\mathrm{OCT}$ is feasible for the OCT-B problem in Eq.~\eqref{eq:oct_b}, and the OCT-B objective value at the OCT-B optimum is no greater than the OCT-B objective evaluated at $T^*_\mathrm{OCT}$,
\begin{equation} \label{eq:feasibility}
    J_\mathrm{OCT\text{-}B}(T^*_\mathrm{OCT\text{-}B}) \leq J_\mathrm{OCT\text{-}B}(T^*_\mathrm{OCT}).
\end{equation}
\end{proposition}

\begin{proof}
We exhibit a feasible point of Eq.~\eqref{eq:oct_b} built from the tree structure of $T^*_\mathrm{OCT}$, then conclude by invoking the optimality of $T^*_\mathrm{OCT\text{-}B}$.
Take the OCT-B tree variables to be the OCT optimum, $(\bm a, \bm d, \bm\tau) = (\bm a^*, \bm d^*, \bm\tau^*)$.
The remaining OCT-B variables are derived from this tree as follows.
\begin{enumerate}
\item \emph{Tree-structure constraints.} The OCT-B constraints on $(\bm a, \bm d, \bm\tau)$ are identical in form to those of OCT in Eq.~\eqref{eq:oct}, so they are satisfied by construction.

\item \emph{Original-sample routing.} Route the original training data $\mathcal{D}$ through $T^*_\mathrm{OCT}$ to determine the routing variables $z_{it}$ and the leaf-active indicators $\ell_t$. These are the same values OCT itself produces, so they satisfy the routing and $N_\mathrm{min}$ constraints in Eq.~\eqref{eq:oct_b}.

\item \emph{Original-data class counts and shared leaf label.} Define $N_{kt}$ from $z_{it}$ via Eq.~\eqref{eq:N_kt_orig}. Set $c_{kt}$ equal to OCT's optimal $c^*_{kt}$, which is the original-data majority class at leaf $t$ and therefore satisfies the argmax constraint Eq.~\eqref{eq:argmax} together with the budget constraint $\sum_k c_{kt} = \ell_t$.

\item \emph{Bag-indexed routing and counts.} For each $b = 1, \ldots, B$, route the bootstrap dataset $\mathcal{D}^{(b)}$ through the same tree $T^*_\mathrm{OCT}$ to determine $z_{it}^{(b)}$, the per-bag class counts $N_{kt}^{(b)}$, and the per-bag totals $N_t^{(b)}$. The routing constraints for the bag variables have the same form as those for the original data in step~2, so they are satisfied.

\item \emph{Bag losses.} Let $c^*_t$ denote the class with $c_{c^*_t, t} = 1$. Set $L_t^{(b)} = N_t^{(b)} - N_{c^*_t, t}^{(b)}$, the count of bag-$b$ observations at leaf $t$ that disagree with the shared label. The lower bound Eq.~\eqref{eq:loss_lower_bound} at $k = c^*_t$ holds with equality, and at every $k \neq c^*_t$ the slack $-n(1 - c_{kt}) = -n$ makes it trivially satisfied. The bounds $L_t^{(b)} \geq 0$ and $L_t^{(b)} \leq N_t^{(b)}$ both follow from $0 \leq N_{c^*_t, t}^{(b)} \leq N_t^{(b)}$.

\item \emph{Conclusion.} Steps 1--5 produce a feasible OCT-B assignment built from $T^*_\mathrm{OCT}$, so $T^*_\mathrm{OCT}$ lies in the OCT-B feasible set.
By definition, $T^*_\mathrm{OCT\text{-}B}$ minimizes the OCT-B objective over that feasible set, so its OCT-B objective value is at most the OCT-B objective evaluated at any other point of the set.
Applying this with $T^*_\mathrm{OCT}$ as the comparison point gives the inequality in Eq.~\eqref{eq:feasibility}.
\end{enumerate}
\end{proof}

Proposition~\ref{prop:feasibility} shows that any tree OCT can produce is also reachable by OCT-B.
OCT-B optimizes over an objective that aggregates bagged losses rather than evaluating loss on a single realization, and may therefore find a tree with a strictly lower OCT-B objective value, though this is not guaranteed in practice.

\begin{proposition}[Bootstrap Approximation] \label{prop:bootstrap_approximation}
Let~$\mathrm{loss}(T, \mathcal{D}')$ denote the misclassification loss of the tree $T$ (using its original-data majority leaf labels) evaluated on dataset $\mathcal{D}'$.
The ideal training objective is the expected loss under the true data-generating distribution~$\mathcal{P}$
\begin{equation} \label{eq:true_expected_loss}
    \mathbb{E}_{\mathcal{D}'\sim\mathcal{P}^n}\!\left[\frac{\mathrm{loss}(T, \mathcal{D}')}{\hat{L}'}\right],
\end{equation}
where~$\hat{L}'$ is the baseline misclassification on $\mathcal{D}'$.
Because $c_{kt}$ in OCT-B is shared across bags and tied to the original-data majority class (Section~\ref{subsec:octb_shared_c}), the per-bag loss variable $L_t^{(b)}$ in the OCT-B objective measures exactly $\mathrm{loss}$ of~$T$ evaluated on $\mathcal{D}^{(b)}$ at leaf $t$.
The loss term of the OCT-B objective is therefore a Monte Carlo estimate of the bootstrap expected deployed loss, which satisfies
\begin{equation} \label{eq:octb_expected_loss}
    \frac{1}{B}\sum_{b=1}^B \frac{\mathrm{loss}(T, \mathcal{D}^{(b)})}{\hat{L}^{(b)}} \xrightarrow{B\to\infty} \mathbb{E}_{\mathcal{D}^{(b)}\sim\hat{\mathcal{P}}_n^n}\!\left[\frac{\mathrm{loss}(T, \mathcal{D}^{(b)})}{\hat{L}^{(b)}}\right],
\end{equation}
where~$\hat{\mathcal{P}}_n$ is the empirical distribution placing mass $\frac{1}{n}$ on each observation in~$\mathcal{D}$, the standard nonparametric estimate of~$\mathcal{P}$.
The complexity penalty $\alpha \sum_t d_t$ in $J_\mathrm{OCT\text{-}B}$ is constant in $B$ and does not enter the convergence statement.
\end{proposition}

\begin{proof}
The proposition asserts two facts: that at the integer optimum the OCT-B per-bag loss variable equals $\mathrm{loss}(T, \mathcal{D}^{(b)})$, and that the empirical bag-average converges to the bootstrap expectation as $B \to \infty$.
Step~1 is needed because the OCT-B objective sums the MIP variable $L_t^{(b)}$, whereas the convergence statement in Eq.~\eqref{eq:octb_expected_loss} is about the deterministic $\mathrm{loss}(T, \mathcal{D}^{(b)})$. Once step~1 establishes that the two coincide at the integer optimum, step~2 can apply the Law of Large Numbers directly.
We establish each in turn.
\begin{enumerate}
\item \emph{Per-bag loss variable equals $\mathrm{loss}(T, \mathcal{D}^{(b)})$ at the integer optimum.}
This step equates two distinct objects: the MIP decision variable $\sum_t L_t^{(b)}$ that the OCT-B objective sums, and the deterministic misclassification count $\mathrm{loss}(T, \mathcal{D}^{(b)})$ obtained by routing $\mathcal{D}^{(b)}$ through the deployed tree $T$. The first is set by the solver subject to the constraints in Eq.~\eqref{eq:oct_b}. The second is fixed once $T$ and $\mathcal{D}^{(b)}$ are fixed.

At the integer optimum of Eq.~\eqref{eq:oct_b}, the argmax constraint Eq.~\eqref{eq:argmax} together with the budget constraint $\sum_k c_{kt} = \ell_t$ forces exactly one class $c^*_t$ to have $c_{c^*_t, t} = 1$ at each active leaf $t$.
The bag-loss lower bound Eq.~\eqref{eq:loss_lower_bound} at $k = c^*_t$ then reduces to $L_t^{(b)} \geq N_t^{(b)} - N_{c^*_t, t}^{(b)}$, which is the count of bag-$b$ observations at leaf $t$ that disagree with the deployed label $c^*_t$.
For every $k \neq c^*_t$, the slack term $-n(1 - c_{kt}) = -n$ makes the lower bound trivially satisfied.
The objective minimizes $L_t^{(b)}$ and the formulation imposes $L_t^{(b)} \geq 0$, so at the integer optimum $L_t^{(b)}$ binds at the lower bound from $k = c^*_t$.
This gives $L_t^{(b)} = N_t^{(b)} - N_{c^*_t, t}^{(b)}$, which is exactly the contribution of leaf $t$ to $\mathrm{loss}(T, \mathcal{D}^{(b)})$.

\item \emph{Empirical bag-average converges to the bootstrap expectation.}
Summing the per-bag leaf losses from step~1 over $t \in \mathcal{T}_\text{L}$ gives $\sum_{t} L_t^{(b)} = \mathrm{loss}(T, \mathcal{D}^{(b)})$, so the OCT-B per-bag summand satisfies $(1/\hat{L}^{(b)}) \sum_t L_t^{(b)} = \mathrm{loss}(T, \mathcal{D}^{(b)}) / \hat{L}^{(b)}$.
The $B$ bootstrap datasets $\mathcal{D}^{(b)}$ are i.i.d.\ draws from $\hat{\mathcal{P}}_n^n$, so the random variables $\mathrm{loss}(T, \mathcal{D}^{(b)}) / \hat{L}^{(b)}$ are i.i.d.\ and bounded.
The Law of Large Numbers applied to their sample mean yields the convergence in Eq.~\eqref{eq:octb_expected_loss}.
\end{enumerate}
\end{proof}

Proposition~\ref{prop:bootstrap_approximation} makes precise the sense in which OCT-B's training objective is a closer approximation to the out-of-sample loss than OCT's is.
The argument compares three quantities. Throughout this comparison the complexity term $\alpha \sum_t d_t$ from the full objective $J_\mathrm{OCT\text{-}B}$ in Eq.~\eqref{eq:J_octb} is suppressed. The bagging argument is about the loss term alone.
The ideal objective $J_{\mathrm{pop}}(T) = \mathbb{E}_{\mathcal{D}' \sim \mathcal{P}^n}[\mathrm{loss}(T, \mathcal{D}') / \hat L']$ from Eq.~\eqref{eq:true_expected_loss} is the expected deployed loss on a fresh size-$n$ sample from the population.
OCT's training objective $J_{\mathrm{OCT}}(T) = \mathrm{loss}(T, \mathcal{D}) / \hat L$ is the value of $J_{\mathrm{pop}}$'s integrand at the single observed sample $\mathcal{D}$.
OCT-B's large-$B$ objective $J_{\mathrm{boot}}(T) = \mathbb{E}_{\mathcal{D}^{(b)} \sim \hat{\mathcal{P}}_n^n}[\mathrm{loss}(T, \mathcal{D}^{(b)}) / \hat L^{(b)}]$ averages the same integrand under the bootstrap distribution, and Proposition~\ref{prop:bootstrap_approximation} establishes that the loss term of the OCT-B objective is a Monte Carlo estimate of it.

$J_{\mathrm{OCT}}$ is a one-point estimate of $J_{\mathrm{pop}}$, so a tree can drive $J_{\mathrm{OCT}}$ small by adapting to noise in $\mathcal{D}$ even when $J_{\mathrm{pop}}$ at the same tree is much larger.
$J_{\mathrm{boot}}$ averages the integrand over $\hat{\mathcal{P}}_n^n$, the standard nonparametric estimate of $\mathcal{P}^n$, so $J_{\mathrm{boot}}(T)$ approximates $J_{\mathrm{pop}}(T)$ for moderately large $n$.
A tree with low $J_{\mathrm{boot}}$ must perform well across the variability induced by resampling, which is a stronger requirement than performing well on a single sample.

Combined with Proposition~\ref{prop:feasibility}, this yields a dominance argument.
Proposition~\ref{prop:feasibility} shows that OCT-B's feasible set contains the OCT optimum $T^*_\mathrm{OCT}$, so OCT-B can always match what OCT achieves on its own objective.
OCT-B is also free to choose a tree with strictly lower $J_{\mathrm{boot}}$, and a tree with lower $J_{\mathrm{boot}}$ tends to have lower $J_{\mathrm{pop}}$ because $J_{\mathrm{boot}}$ is a closer approximation to $J_{\mathrm{pop}}$.
OCT-B therefore has the room to outperform OCT on the deployment metric of interest.

Three caveats apply.
First, optimizing an approximation in place of the ideal objective is a heuristic rather than a theorem, and a closer approximation does not guarantee a better solution on $J_{\mathrm{pop}}$.
Second, the gap between $J_{\mathrm{boot}}$ and $J_{\mathrm{pop}}$ depends on the original training-set size $n$, not on $B$, so increasing $B$ alone does not improve the approximation's quality once the Monte Carlo error in Eq.~\eqref{eq:octb_expected_loss} is small.
Third, the OCT-B MIP is larger than the OCT MIP, and on a finite time budget the solver may return a suboptimal OCT-B solution, which can erase the approximation advantage in practice.

The fact that the OCT-B per-bag loss variable equals the deployed loss is central to this argument.
An alternative formulation with bag-indexed leaf-class indicators $c_{kt}^{(b)}$ would let the optimizer relabel the leaf per bag, making the training objective a strict lower bound on the deployed loss and breaking the approximation relationship above.
Whether the approximation advantage translates to meaningfully better out-of-sample accuracy in practice is an empirical question addressed in Section~\ref{sec:empirical}.

\section{Empirical Results}
\label{sec:empirical}

Empirical results are forthcoming.
Our evaluation will follow the benchmark design of \textcite{bertsimasOptimalClassificationTrees2017}, comparing OCT-B against CART, OCT, and the random forest on the 54 UCI datasets used in that work.
We will report out-of-sample accuracy, training time, and optimality gap as a function of the number of bootstrap samples $B$, tree depth $D$, and complexity parameter $\alpha$.
The primary baseline is OCT, as OCT-B is a direct modification of that formulation.
The random forest serves as a reference point for the best out-of-sample accuracy achievable without the interpretability constraint.

We will also assess computational scalability by reporting wall-clock training time and MIP optimality gap as a function of~$n$, $p$, $D$, and~$B$.
Because OCT-B introduces $B$ copies of the per-bag routing variable $z_{it}^{(b)}$ and per-bag count/loss variables, its computational cost in the full MIP is expected to scale roughly linearly in~$B$ relative to OCT. The Benders decomposition (Section~\ref{sec:computational}) avoids materializing these variables and exhibits sub-linear growth in~$B$.
We will characterize the trade-off between the number of bootstrap samples and predictive performance to provide practical guidance for selecting $B$.

\section{Conclusion}
\label{sec:conclusion}

We have introduced OCT-B, a MIO-based method for learning interpretable classification trees that incorporates bootstrap aggregation into the training objective.
OCT-B minimizes the average normalized misclassification loss of the tree over~$B$ bootstrap samples, approximating the expected loss under the empirical data-generating distribution.
A key design choice is to share the leaf-class indicator $c_{kt}$ across bags and tie it to the original-data majority class via an argmax constraint. This aligns the training objective with the OCT-B tree's loss, so a tree's OCT-B objective value reflects what the same tree would achieve at test time, averaged over bootstrap samples.
We have shown that the OCT-optimal tree can be embedded as a feasible point of OCT-B, so the OCT-B optimum achieves an OCT-B objective value no worse than that of the OCT optimum. We have also shown that the loss term of the OCT-B objective converges to the bootstrap expected deployed loss as~$B \to \infty$.
We further introduced structural constraints based on routing the original (non-bootstrapped) training sample through the shared tree, which enforces the minimum-leaf-size constraint independently of bootstrap variance.
To address the computational challenge of scaling to large $B$, we have developed a Benders decomposition approach that avoids instantiating the~$O(n \cdot |\mathcal{T}_\text{L}| \cdot B)$ routing variables. Supporting techniques include OCT warm starts, threshold discretization, and subtree-level Benders cuts that add one valid inequality per internal node of each evaluated tree. Cuts are deduplicated within each callback invocation, and a restart mechanism manages cut pool size by retaining the cuts with the highest loss values.

OCT-B is intended to sit between OCT and the random forest in out-of-sample accuracy, occupying a middle ground between a single globally optimal tree and a large ensemble.
It preserves interpretability by constructing a single tree while using the bootstrap distribution to reduce potential overfitting.
We anticipate OCT-B to be most useful in settings where interpretability is required and where additional computation time is acceptable.
Empirical validation will be necessary to assess whether these theoretical motivations translate to consistent gains in practice.

Future work includes empirical validation on benchmark datasets, analysis of theoretical convergence rates for the bootstrap expected loss approximation, and extensions to regression and survival analysis.

\paragraph{Acknowledgments.}
None.

\paragraph{Code availability.}
Implementations of all experiments will be released in a public git repository upon completion of the empirical study.

\paragraph{Data availability.}
All datasets used in this study are publicly available in the git repository.

\printbibliography

\end{document}